\documentclass{article}

\usepackage{iclr2027_conference,times}

\usepackage[utf8]{inputenc}
\usepackage[T1]{fontenc}
\usepackage{url}
\usepackage{booktabs}
\usepackage{capt-of}
\usepackage{amsfonts}
\usepackage{nicefrac}
\usepackage{microtype}
\usepackage{needspace}
\usepackage{placeins}
\usepackage[table,dvipsnames]{xcolor}
\usepackage{xspace}
\usepackage{amsmath,amssymb,amsfonts}
\usepackage{amsthm}

\theoremstyle{plain}

\theoremstyle{definition}

\theoremstyle{remark}

\usepackage{lipsum}
\usepackage{array}
\usepackage{epsfig}
\usepackage{graphicx}
\usepackage{float}
\usepackage{wrapfig}
\usepackage{bm,xspace}
\usepackage{comment}
\usepackage{multirow}
\usepackage{balance}
\usepackage{url}
\usepackage{booktabs}
\usepackage{etoolbox,siunitx}
\usepackage{calc}
\usepackage{pifont,hologo}
\usepackage{color}
\usepackage{adjustbox}
\usepackage{amsmath}
\usepackage{enumitem}
\usepackage{bbding}  %
\usepackage[normalem]{ulem}  %
\usepackage{contour}
\usepackage{soul}%
\usepackage{tocloft} %
\usepackage{etoc} %

\usepackage{multirow}

\DeclareRobustCommand{\method}{\texorpdfstring{\textcolor{black}{\ensuremath{\mathrm{R}^{2}}}}{R2}\xspace}

\definecolor{blue}{HTML}{004bb3}
\definecolor{red}{HTML}{cc1100}
\definecolor{orange}{HTML}{cc7700}
\definecolor{gray}{HTML}{efefef}
\definecolor{accgray}{RGB}{239,239,239}
\definecolor{darkgreen}{HTML}{228B22}
\definecolor{darkgray}{HTML}{757575}

\definecolor{cite}{HTML}{3270b5}
\definecolor{link}{HTML}{b53532}
\definecolor{link}{HTML}{cc1100}
\definecolor{scratch}{HTML}{001219}
\definecolor{pretrain}{HTML}{0A9396}

\definecolor{citecolor}{HTML}{0071BC}
\definecolor{linkcolor}{HTML}{ED1C24}
\definecolor{kittiheader}{RGB}{229,225,245}
\definecolor{nuscenesheader}{RGB}{225,232,243}

\definecolor{kittitext}{RGB}{88,46,112}
\definecolor{nuscenestext}{RGB}{47,85,151}

\newlength\savewidth

\definecolor{ablationgreen}{RGB}{40,167,69}
\definecolor{ablationred}{RGB}{220,53,69}

\renewcommand{\eqref}[1]{Eq.~\ref{#1}}

\newcolumntype{x}[1]{>{\centering\arraybackslash}p{#1}}
\newcolumntype{y}[1]{>{\raggedright\arraybackslash}p{#1}}
\newcolumntype{z}[1]{>{\raggedleft\arraybackslash}p{#1}}

\DeclareMathSymbol{@}{\mathord}{letters}{"3B}

\makeatletter
\DeclareRobustCommand\onedot{\futurelet\@let@token\@onedot}
\def\@onedot{\ifx\@let@token.\else.\null\fi\xspace}

\newcommand*{\Rom}[1]{\expandafter\@slowromancap\romannumeral #1@}
\newcommand*{\rom}[1]{\expandafter\romannumeral #1}

\def\1{\bm{1}}

\DeclareMathAlphabet{\mathsfit}{\encodingdefault}{\sfdefault}{m}{sl}
\SetMathAlphabet{\mathsfit}{bold}{\encodingdefault}{\sfdefault}{bx}{n}

\let\originalleft\left
\let\originalright\right
\renewcommand{\left}{\mathopen{}\mathclose\bgroup\originalleft}
\renewcommand{\right}{\aftergroup\egroup\originalright}

\usepackage[
  pagebackref,
  breaklinks=true,
  colorlinks,
  citecolor=citecolor,
  linkcolor=linkcolor,
  bookmarks=false
]{hyperref}

\definecolor{attcolor}{rgb}{0,0.5,0.9}
\definecolor{convcolor}{rgb}{1,0.7,0}
\definecolor{mlpcolor}{rgb}{0.9,0.3,0.4}
\definecolor{othercolor}{rgb}{0.8,0.4,0.9}
\definecolor{attconvcolor}{rgb}{0,0.6,0.1}
\definecolor{wihtecolor}{rgb}{1,1,1}
\definecolor{blackcolor}{rgb}{0,0,0}
\definecolor{RowColor}{rgb}{0.97,0.97,1}
\definecolor{green1}{RGB}{148,193,117}
\definecolor{green2}{RGB}{90,138,57}

\def\attsymbol{\textcolor{attcolor}{$\clubsuit$}}
\def\biassymbol{\textcolor{othercolor}{$\diamondsuit$}}

\newcommand{\Rcol}{red}

\title{%
	\smash{\hypertarget{paper:title}{}}%
	\textcolor{\Rcol}{R}$^{2}$: Geometric \textcolor{\Rcol}{R}egressors Are Effective Point Cloud \textcolor{\Rcol}{R}egistration Learners%
}

\author{%
  \textbf{Hao Deng\textsuperscript{1} \quad Xiangtai Yang\textsuperscript{1} \quad Runzhao Yao\textsuperscript{2} \quad Hao Hu\textsuperscript{1}} \\[2pt]
  \textbf{Zhiqiang Tian\textsuperscript{1} \quad Lin Wang\textsuperscript{3}\thanks{Corresponding authors.} \quad Shaoyi Du\textsuperscript{1}\footnotemark[1]} \\[4pt]
  {\small\normalfont\textsuperscript{1}State Key Laboratory of Human-Machine Hybrid Augmented Intelligence,} \\
  {\small\normalfont Institute of Artificial Intelligence and Robotics, Xi'an Jiaotong University} \\[2pt]
  {\small\normalfont\textsuperscript{2}College of Artificial Intelligence, Institute of Robotics and Automatic Information System (IRAIS),} \\
  {\small\normalfont Tianjin Key Laboratory of Intelligent Robotics, Nankai University} \\[2pt]
  {\small\normalfont\textsuperscript{3}School of Electronic Information, Northwest University} \\[2pt]
  {\fontsize{8}{10}\selectfont\normalfont\texttt{\{denghao293, yangxiangtai, huhao\}@stu.xjtu.edu.cn} \quad \texttt{yaorunzhao@nankai.edu.cn}} \\
  {\fontsize{8}{10}\selectfont\normalfont\texttt{\{zhiqiangtian, dushaoyi\}@xjtu.edu.cn} \quad \texttt{wanglin@nwu.edu.cn}}
}

\iclrfinalcopy

\begin{document}

\maketitle

\begin{abstract}
  We propose \method, a point cloud registration framework that recasts registration as one-shot shared geometry regression. 
  Instead of learning explicit correspondences or descriptors, \method predicts a shared, pair-conditioned canonical space for both partial observations. 
  Using a compact set of geometric anchors, \method assigns canonical coordinates to sampled points from both views, including points outside the overlapping regions. 
  Correspondences are then derived naturally from the predicted canonical geometry through mutual nearest-neighbor matching, and the rigid transformation is recovered in the original Euclidean space using a closed-form SVD-based Kabsch solver.
  To improve canonicalization under partial overlap, we introduce a cross-view geometric coupling loss that complements the coordinate regression loss with relational supervision. 
  The resulting framework requires only pairwise pose supervision to construct canonical targets and does not rely on annotated point-wise correspondence labels. 
  Experiments on 3DMatch and 3DLoMatch demonstrate that \method achieves competitive registration accuracy with a simple RANSAC-free inference pipeline and favorable speed--accuracy trade-offs.
  Project page: \url{https://github.com/DengH293/R2}.
\end{abstract}

\begingroup
\setlength{\parskip}{4pt plus 1pt minus 1pt}
\section{Introduction}
\label{sec:intro}

Point cloud registration is a fundamental problem in 3D perception. It aligns 3D observations acquired from different viewpoints and sampling conditions into a common coordinate frame, and underpins applications such as 3D reconstruction~\citep{monji2023review}, robotic navigation, SLAM, and autonomous driving~\citep{zheng2022global, shi2023rdmnet}. 
Although point clouds provide explicit 3D coordinates, different observations are typically incomplete and non-identical samples of the same scene. Occlusion, sparse sampling, and density variation further complicate cross-view geometric association. As a result, point cloud registration has long been formulated as a correspondence discovery problem: establish cross-view correspondences first, and then recover the rigid transformation under geometric constraints~\citep{besl1992method, du2007icp, zhang2021fast, aoki2019pointnetlk, huang2021predator, qin2023geotransformer}.

Recent advances in image-based 3D reconstruction suggest another perspective.
Methods such as DUSt3R~\citep{wang2024dust3r}, VGGT~\citep{wang2025vggt}, and $\pi^3$~\citep{wang2025pi} directly predict 3D geometric representations through feed-forward networks, reducing reliance on explicit correspondence search and back-end optimization. These developments motivate treating shared scene geometry itself as the prediction target for point cloud registration.
Here, the geometry of each observation is already available; the remaining task is to infer how the two partial observations fit together.
This suggests learning to place both observations into a shared coordinate frame, so that their predicted geometry provides the basis for registration.

Predictive formulations have also been explored within point cloud registration.
REGTR~\citep{yew2022regtr} directly regresses cross-view correspondence coordinates, demonstrating that registration can be performed without descriptor matching.
More recent methods, including RPF~\citep{sun2025rectified} and RAP~\citep{pan2025register}, generate aligned point configurations through learned geometric flows, but recover the final geometry progressively through multiple integration steps.
These approaches motivate a formulation that combines shared geometric prediction with single-pass inference.
Rather than predicting correspondence coordinates in the opposite view or progressively transporting points toward alignment, we ask:
\emph{Can a feed-forward network jointly regress both partial observations into a shared geometric configuration in a single forward pass?}

\begin{figure}[t!]
	\vspace{-1.5mm}
	\centering
	\includegraphics[width=0.95\linewidth]{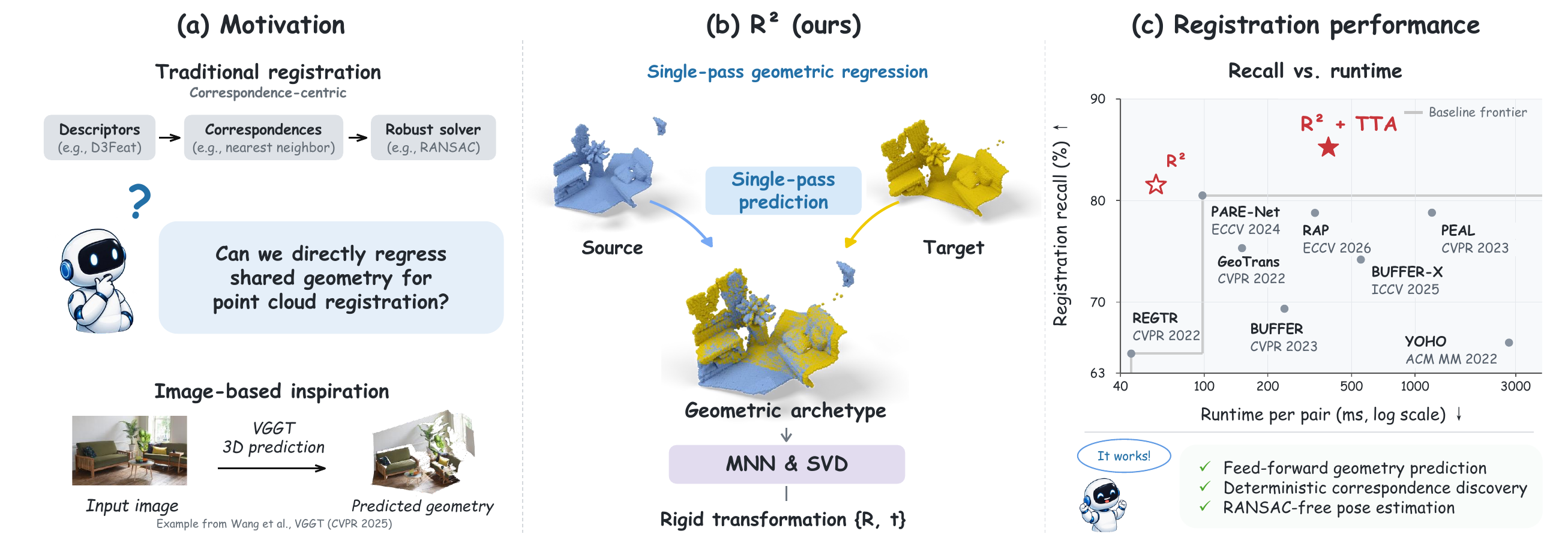}
	\vspace{-2.5mm}
	\caption{From descriptor matching to shared geometry regression. (a) Motivation: conventional descriptor-based registration and feed-forward 3D prediction from images. (b) \method predicts canonical coordinates for both input point clouds in a shared, pair-conditioned frame, then recovers the pose through MNN matching and the Kabsch solver. (c) Registration recall versus runtime on 3DLoMatch.}
	\label{fig:overview}
	\vspace{-3mm}
\end{figure}

Despite the availability of input geometry, predicting a shared configuration remains challenging.
First, point clouds contain numerous irregularly sampled points.
We must efficiently organize them into informative units that preserve local geometry and position for relational reasoning.
Second, limited overlap and the absence of dense appearance cues provide little direct evidence for learning how the two observations fit together.
We must therefore learn cross-view geometric relations that support a consistent shared configuration.

To address these challenges, we propose \method, a one-shot shared geometry regression framework.
We organize each observation into compact geometric anchors combining sparse local features and positional encoding, enabling efficient within-view and joint attention to predict coordinates in a pair-conditioned canonical space.
To learn consistent cross-view structure from limited shared evidence, we combine a coordinate regression loss over all anchors, including non-overlapping regions, with a cross-view geometric coupling loss that preserves local angular relations.
At inference, mutual nearest-neighbor (MNN) matching in the predicted space establishes correspondences, and an SVD-based Kabsch solver recovers the pose from matched input points (MNN+SVD), without RANSAC.
Explicit predictions enable rigidity-guided test-time augmentation for improved robustness.

Our main contributions are as follows:
\begin{itemize}[leftmargin=12pt,topsep=2pt,itemsep=2pt]
	\item We recast point cloud registration as feed-forward shared geometry regression, demonstrating that shared scene geometry can be directly regressed from partially overlapping point clouds in a single forward pass.
	
	\item We introduce a cross-view geometric coupling loss that constrains local angular relations across observations.
	By supervising the relative arrangement of canonical predictions alongside individual coordinates, it promotes geometry that supports reliable correspondence recovery, particularly under limited overlap.
	
	\item We demonstrate competitive single-pass registration performance
	on 3DMatch and 3DLoMatch, with further gains in registration recall
	through rigidity-guided test-time augmentation.
	These results support feed-forward shared geometry regression
	as an effective approach to registration.
\end{itemize}

\section{Related Work}
\label{sec:related_work}

\textbf{Descriptor-based matching.}
Descriptor-based methods establish cross-view correspondences through feature similarities and recover the rigid transformation from the matched points.
Early approaches use handcrafted descriptors~\citep{rusu2009fast,tombari2010unique} or learned local representations~\citep{zeng20173dmatch,khoury2017learning,gojcic2019perfect,ao2021spinnet}, while scene-wise networks support efficient feature extraction and coarse-to-fine matching~\citep{fcgf,bai2020d3feat,huang2021predator,CoFiNet,peal}.
Subsequent work improves matching through rotation-invariant/equivariant representations~\citep{yoho,roreg}, cross-view attention~\citep{chen2024dynami,fu2025dua}, multi-domain context integration~\citep{lin2026mci}, and broader generalization~\citep{ao2023buffer,seo2025bufferx}.
GeoTransformer~\citep{qin2023geotransformer} encodes pairwise distances and triplet angles to learn geometric features for matching.
Our method instead matches points through predicted coordinates in a shared space.

\textbf{Direct registration and correspondence regression.}
Learning-based alternatives to descriptor matching include feature-metric alignment~\citep{aoki2019pointnetlk,li2021pointnetlk}, pose estimation from soft correspondences~\citep{wang2019deep,wang2019prnet,yew2020rpm}, and probabilistic registration with learned Gaussian mixtures~\citep{yuan2020deepgmr}.
REGTR~\citep{yew2022regtr} predicts cross-view corresponding positions and overlap scores for RANSAC-free registration, while UniCorrn~\citep{goswami2026unicorrn} unifies query-based correspondence prediction across 2D and 3D modalities.
FUSER~\citep{jiang2026fuser} predicts multiview poses in a feed-forward pass, with optional diffusion refinement.
\method instead jointly predicts both views in a pair-conditioned canonical space.

\textbf{Geometric prediction and generation.}
Image-based methods such as DUSt3R~\citep{wang2024dust3r}, VGGT~\citep{wang2025vggt}, and $\pi^3$~\citep{wang2025pi} directly predict 3D geometry through feed-forward networks, motivating shared geometry prediction for point cloud registration.
In the point cloud domain, Rectified Point Flow~\citep{sun2025rectified} learns point-wise velocity fields for registration and assembly, while RAP~\citep{pan2025register} extends flow-based geometric generation to scalable multi-view registration.
These methods recover aligned configurations through multiple flow integration steps; related diffusion approaches also use iterative generation for pose estimation~\citep{yuan2025precision,wu2023pcrdiffusion,jiang2023se}.
For pairwise registration, \method predicts the shared configuration in one forward pass and recovers the pose deterministically via MNN+SVD.

\vspace{-2mm}
\section{Preliminaries}
\label{sec:prelim}
\vspace{-2mm}
\subsection{Problem Statement}
\label{sec:prelim_problem}

We consider pairwise rigid point cloud registration. 
Each point cloud $\mathcal{P}^{v}=\{\mathbf{p}^{v}_i\}_{i=1}^{N_v}\subset\mathbb{R}^3$
is associated with a view index $v\in\{s,t\}$, where $s$ and $t$ denote the source and target views.
The goal is to estimate a rigid transformation 
$\mathbf{T}_{s\rightarrow t}=(\mathbf{R},\mathbf{t})\in SE(3)$ satisfying
\begin{equation}
	\min_{\mathbf{R}\in SO(3),\,\mathbf{t}\in\mathbb{R}^3}
	\sum_{(i,j)\in\mathcal{C}}
	\left\|
	\mathbf{R}\mathbf{p}^{s}_i+\mathbf{t}-\mathbf{p}^{t}_j
	\right\|_2^2 ,
	\label{eq:icp_p2p}
\end{equation}
where $\mathcal{C}$ denotes the unknown cross-view correspondence set.
While descriptor-based methods establish correspondences through feature matching, we recover them from a predicted shared geometric configuration of the two observations.

\subsection{From Correspondences to Canonicalization}
\label{sec: From Correspondences to Canonicalization}

For each training pair, we jointly center and scale the original point clouds to obtain normalized coordinates $\bar{\mathbf{p}}^v_i$.
Using the corresponding ground-truth rotation $\mathbf{R}^{*}$ and normalized translation $\bar{\mathbf{t}}^{*}$, we map both observations into a shared canonical frame.
We split the relative translation symmetrically to place the shared origin midway between the two view origins, balancing their translational displacements toward the canonical frame.
Taking the source as reference, we define
\begin{equation}
    \mathbf{x}^{s*}_i=\bar{\mathbf{p}}^s_i+\tfrac12(\mathbf{R}^{*})^{\top}\bar{\mathbf{t}}^{*},
    \qquad
    \mathbf{x}^{t*}_j=(\mathbf{R}^{*})^{\top}\left(\bar{\mathbf{p}}^t_j-\tfrac12\bar{\mathbf{t}}^{*}\right).
    \label{eq:canon_target}
\end{equation}
For a target reference, both canonical targets are additionally rotated by $\mathbf{R}^{*}$.
Although these targets can be constructed directly from ground-truth poses, predicting them from partially overlapping observations remains challenging.
Each input already provides its observed 3D geometry; the central difficulty is learning how the two observations fit together when shared evidence is scarce.
REGTR~\citep{yew2022regtr} handles partial overlap through overlap-weighted correspondence supervision and confidence-weighted pose estimation.
Our insight is that reliable registration depends on both the reliability of individual predictions and their relative arrangement.
We therefore combine coordinate supervision over all sampled anchors, $\mathcal{L}_{\mathrm{reg}}$ (Eq.~\ref{eq:canonical_mse}), with cross-view geometric coupling, $\mathcal{L}_{\mathrm{coup}}$ (Eq.~\ref{eq:coupling_loss}), without introducing an overlap-confidence prediction objective.
By explicitly supervising local angular relations across views, coupling makes their relative arrangement a direct learning objective.

\vspace{-1.5mm}
\section{\method}
\label{sec:merge}
\vspace{-1.5mm}

\begin{figure*}[t]
	\vspace{-1.5mm}
	\centering
	\includegraphics[width=0.95\linewidth]{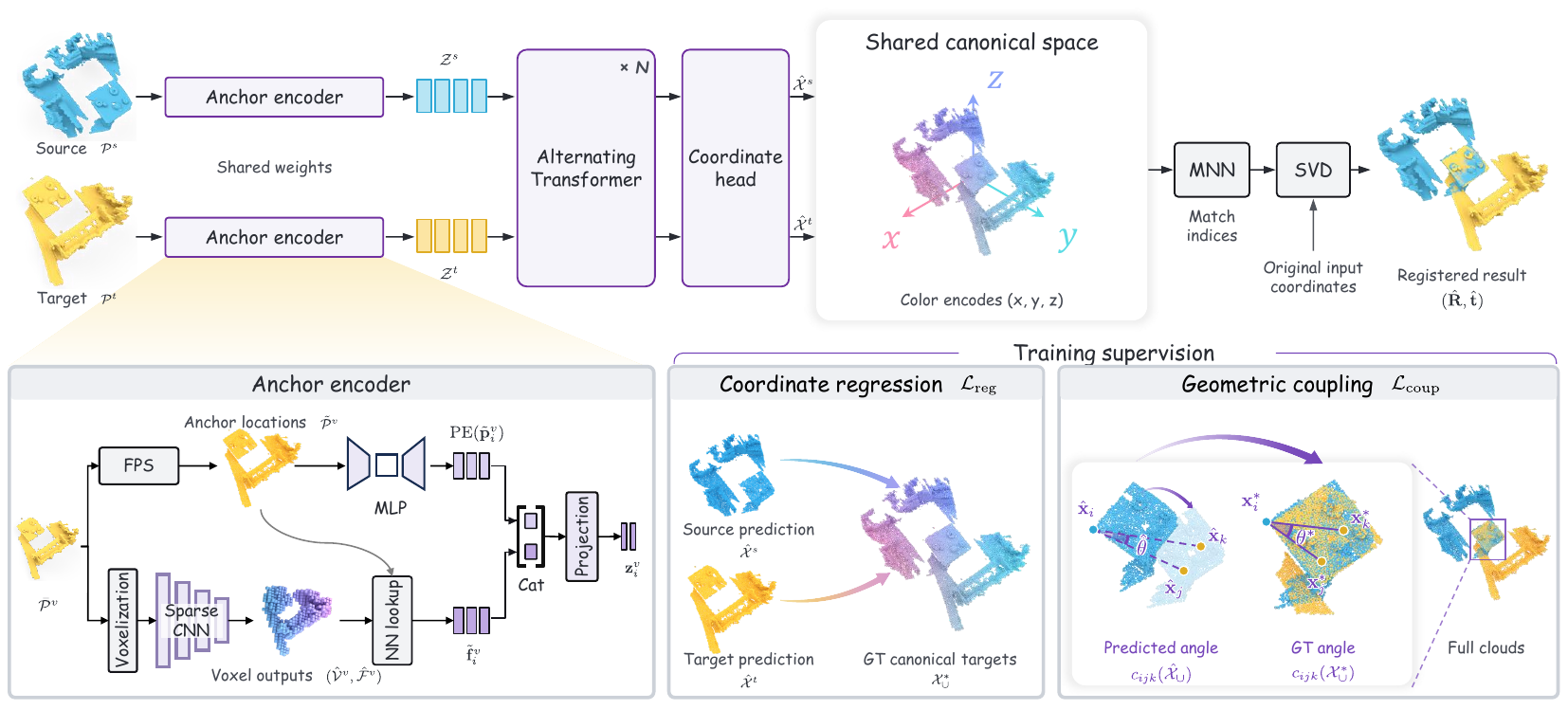}
	\vspace{-3.5mm}
\caption{\textbf{Overview of \method.}
	Shared anchor encoders combine geometric features with positional embeddings at sampled points.
	An alternating Transformer and coordinate head regress anchor coordinates into a pair-conditioned canonical space.
	MNN matching establishes correspondences, while SVD recovers the pose from matched input coordinates.
	The lower panels detail the anchor encoder and training objectives: coordinate regression $\mathcal{L}_{\mathrm{reg}}$ and cross-view geometric coupling $\mathcal{L}_{\mathrm{coup}}$.}
	\label{fig:pipeline}
	\vspace{-3mm}
\end{figure*}

We present \method, a pairwise point cloud registration framework based on one-shot shared geometry regression.
Figure~\ref{fig:pipeline} summarizes the anchor-based architecture, coordinate regression and geometric coupling objectives, and pose recovery procedure.

\subsection{Anchor-based Canonical Regression}
\label{sec:anchor}

\textbf{Anchor Encoder.}
Canonical coordinate regression requires a representation different from descriptor learning.
While descriptors are optimized to capture discriminative local patterns for matching, canonical regression predicts continuous 3D coordinates and therefore requires each prediction unit to preserve both local geometric context and spatial identity.
We define such prediction units as geometric anchors.
Each anchor consists of a continuous 3D location and an associated local geometric feature, serving as the basic unit for canonical coordinate regression.

For each normalized point cloud $\bar{\mathcal{P}}^v=\{\bar{\mathbf{p}}^v_j\}_{j=1}^{N_v}$, FPS selects indices $a_i^v$ and anchor locations
$\tilde{\mathcal{P}}^v=\{\tilde{\mathbf{p}}^v_i=\bar{\mathbf{p}}^v_{a_i^v}\}_{i=1}^{n_v}$.
Below, $\mathbf{x}^{v,*}_i$ denotes the canonical target of the same sampled anchor.
FPS provides broad spatial coverage of the input geometry while reducing the number of regression sites compared with dense point-wise prediction.
The number of anchors can be adjusted to trade off geometric coverage and computational cost.
To provide local geometric context for each anchor, we extract voxel-level features using a sparse 3D encoder.
A sparse CNN with voxel size $\delta$ produces features and their representative locations:
\begin{equation}
    (\hat{\mathcal{V}}^v,\hat{\mathcal{F}}^v)
    =\mathcal{E}_{\mathrm{sp}}(\bar{\mathcal{P}}^v;\delta),
    \quad
    \hat{\mathcal{V}}^v=\{\hat{\mathbf{q}}^v_m\}_{m=1}^{M_v},\quad
    \hat{\mathcal{F}}^v=\{\hat{\mathbf{f}}^v_m\}_{m=1}^{M_v}.
    \label{eq:sparse_backbone}
\end{equation}
Here $M_v$ is the number of output voxels, and $\hat{\mathbf{q}}^v_m$ is the input point nearest to voxel $m$'s center, paired with its feature $\hat{\mathbf{f}}^v_m$.
Features are assigned to anchors by nearest-representative lookup:
\begin{equation}
	\tilde{\mathbf{f}}^{v}_i
	=
	\hat{\mathbf{f}}^{v}_{\mathrm{NN}(\tilde{\mathbf{p}}^{v}_i,\hat{\mathcal{V}}^{v})}.
	\label{eq:voxel_to_point_assign}
\end{equation}

Each anchor receives a two-layer MLP positional embedding and a learned reference-view embedding:
\begin{equation}
	\mathbf{z}^{v}_i
	=
	\mathrm{Proj}([\tilde{\mathbf{f}}^{v}_i;\mathrm{PE}(\tilde{\mathbf{p}}^{v}_i)])+\mathbf{e}_{\mathrm{ref}}(\mathbf{1}[v=r]),
	\label{eq:token_embed}
\end{equation}
Here $r$ is the reference view, $\mathrm{Proj}$ is a learned linear projection, and $\mathbf{e}_{\mathrm{ref}}$ encodes whether $v=r$. The operator $\mathrm{NN}$ returns a nearest-point index.
The resulting anchor tokens $\mathcal{Z}^{v}=\{\mathbf{z}^{v}_i\}_{i=1}^{n_v}$ are then used for cross-view interaction and canonical coordinate regression.

\textbf{Cross-view Canonical Regression.}
The anchor tokens from both views are jointly processed to predict coordinates in the shared canonical space.
The Transformer alternates between within-view attention and joint attention over both views:
\begin{equation}
	(\mathcal{H}^{s},\,\mathcal{H}^{t})
	=
	\mathrm{AltAttn}
	(\mathcal{Z}^{s},\,\mathcal{Z}^{t}),
	\label{eq:alt_attn_block}
\end{equation}
Within-view attention aggregates context, while joint attention exchanges information across views.
The features
$\mathcal{H}^{v}=\{\mathbf{h}^{v}_i\}_{i=1}^{n_v}$
are mapped to canonical coordinates by a regression head:
\begin{equation}
	\hat{\mathbf{x}}^{v}_i
	=
	\mathrm{Reg}(\mathbf{h}^{v}_i),
	\qquad v\in\{s,t\}.
	\label{eq:canonical_coordinate_regression}
\end{equation}
The predicted coordinates
$\hat{\mathcal{X}}^{v}$
form the shared canonical representation for correspondence recovery.

\subsection{Coordinate Regression and Geometric Coupling}
\label{sec:geometry_consistency}

For $n_{\cup}=n_s+n_t$ anchors, the coordinate regression loss $\mathcal{L}_{\mathrm{reg}}$ averages squared errors over all points and coordinate components:
\begin{equation}
	\mathcal{L}_{\mathrm{reg}}
	=
	\frac{1}{3n_{\cup}}
	\sum_{v\in\{s,t\}}
	\sum_{i=1}^{n_v}
	\left\|
	\hat{\mathbf{x}}^{v}_i-\mathbf{x}^{v,*}_i
	\right\|_2^2 .
	\label{eq:canonical_mse}
\end{equation}
This objective directly anchors each prediction to its target canonical position. However, its effectiveness depends on the amount of shared geometry available between the two observations, as observed empirically.
While coordinate regression can recover a consistent configuration when sufficient overlap exists, it becomes more challenging under limited overlap, where scarce shared geometric evidence makes it harder to infer how the two views should be arranged in the shared space.
The limitation is that $\mathcal{L}_{\mathrm{reg}}$ penalizes coordinate errors for each anchor independently.
\textit{It specifies where each anchor should be placed, but does not explicitly penalize errors in geometric relationships between anchors across views.}
Such relational structure is important for correspondence recovery, since small coordinate errors can still lead to inconsistent canonical configurations.

We therefore introduce a cross-view geometric coupling loss $\mathcal{L}_{\mathrm{coup}}$ to provide explicit relational supervision beyond point-wise coordinate regression.
We construct a KNN graph on the ground-truth canonical targets from both views and retain valid cross-view edges. Let $\mathcal{X}_{\cup}^{*}$ and $\hat{\mathcal{X}}_{\cup}$ denote the consistently indexed concatenations of target and predicted anchors.
These heterogeneous edges capture locally shared geometric structures without requiring explicit point-to-point correspondence annotations.
We further form triplets from pairs of heterogeneous edges sharing the same reference point.
For each triplet $(i,j,k)$, with reference point $i$ and opposite-view neighbors $j,k$, we characterize their angular relation using a stabilized cosine:
\begin{equation}
	c_{ijk}(\mathcal{X})
	=
	\frac{
		\left\langle
		\mathbf{x}_{j}-\mathbf{x}_{i},
		\mathbf{x}_{k}-\mathbf{x}_{i}
		\right\rangle
	}
	{
		\|\mathbf{x}_{j}-\mathbf{x}_{i}\|_2
		\|\mathbf{x}_{k}-\mathbf{x}_{i}\|_2+\epsilon
	}.
	\label{eq:angle_relation}
\end{equation}
where $\epsilon>0$ is a small constant for numerical stability.
The coupling loss encourages the predicted canonical space to preserve these local geometric relations:
\begin{equation}
	\mathcal{L}_{\mathrm{coup}}
	=
	\mathbb{E}_{(i,j,k)\sim p_{\mathrm{sample}}}
	\left[
	\phi_{\tau}
	\left(
	c_{ijk}(\hat{\mathcal{X}}_{\cup})
	-
	c_{ijk}(\mathcal{X}^{*}_{\cup})
	\right)
	\right],
	\label{eq:coupling_loss}
\end{equation}
Here $\phi_{\tau}$ applies a squared penalty only to the residual magnitude exceeding tolerance $\tau$.
The sampling distribution selects valid anchors uniformly and two distinct valid opposite-view neighbors uniformly per anchor.
At each supervised layer, the objective combines the coordinate regression and coupling losses:
\begin{equation}
	\mathcal{L}
	=
	\lambda_{\mathrm{reg}}\mathcal{L}_{\mathrm{reg}}
	+
	\lambda_{\mathrm{coup}}\mathcal{L}_{\mathrm{coup}} .
	\label{eq:overall_loss}
\end{equation}
To provide intermediate supervision during canonicalization, we introduce Deep Canonical Supervision (DCS). 
Both objectives are also applied at layers 4, 8, and 12.

\subsection{From Regression to Registration}
\label{sec:pose_recovery}

Given the predicted canonical coordinates
$\hat{\mathcal{X}}^{s}=\{\hat{\mathbf{x}}^{s}_i\}_{i=1}^{n_s}$ and
$\hat{\mathcal{X}}^{t}=\{\hat{\mathbf{x}}^{t}_j\}_{j=1}^{n_t}$,
we recover the source-to-target transform
$\hat{\mathbf{T}}_{s\rightarrow t}=(\hat{\mathbf{R}},\hat{\mathbf{t}})\in SE(3)$.

\textbf{Canonical-space matching.}
We first establish candidate correspondences by mutual nearest neighbors (MNN) in the predicted canonical space:
\begin{equation}
	\hat{\mathcal{C}}
	=
	\left\{(i,j)\ \middle|\
	j=\mathrm{NN}(\hat{\mathbf{x}}^{s}_i,\hat{\mathcal{X}}^{t}),
	\ i=\mathrm{NN}(\hat{\mathbf{x}}^{t}_j,\hat{\mathcal{X}}^{s})
	\right\}.
	\label{eq:canonical_mnn}
\end{equation}
Thus, correspondences are obtained from the predicted canonical coordinates, rather than from descriptor similarities.

\textbf{Closed-form pose recovery.}
With normalization center $\mathbf{c}$ and scale $\alpha$, the original sampled coordinates are $\mathbf{p}_{a_i^v}^v=\alpha\tilde{\mathbf{p}}_i^v+\mathbf{c}$.
Using $\hat{\mathcal{C}}$, we recover the pose in the original coordinate units:
\begin{equation}
	\hat{\mathbf{T}}_{s\rightarrow t}
	=
	\arg\min_{\mathbf{T}\in SE(3)}
	\sum_{(i,j)\in\hat{\mathcal{C}}}
	\left\|
	\mathbf{T}\!\circ\!\mathbf{p}^{s}_{a_i^s}
	-
	\mathbf{p}^{t}_{a_j^t}
	\right\|_2^2,
	\label{eq:pairwise_procrustes}
\end{equation}
where $\mathbf{T}\circ\mathbf{p}=\mathbf{R}\mathbf{p}+\mathbf{t}$. We solve this objective with the Kabsch solver.
No RANSAC-style sampling or iterative pose refinement is used in our default inference pipeline.

\section{Experiments}
\label{sec:experiment}

We evaluate registration accuracy and efficiency on indoor and outdoor benchmarks in Section~\ref{sec:main_results}.
Section~\ref{sec:component_ablations} examines the contributions of network architecture, training objectives, and pose recovery.
Finally, Section~\ref{sec:registration_behavior} investigates the registration potential of canonical geometry, the role of geometric coupling, and the practical benefits of canonicalization.

\subsection{Experimental Setup}
\label{sec:experimental_setup}
\textbf{Datasets and metrics.}
We evaluate on 3DMatch~\citep{zeng20173dmatch}, 3DLoMatch~\citep{huang2021predator}, and KITTI Odometry~\citep{geiger2012we}.
3DMatch contains 62 indoor RGB-D scenes, with 46/8/8 scenes used for training/validation/testing. Its test pairs have more than 30\% overlap; 3DLoMatch contains test pairs with 10--30\% overlap.
We use all 1,279/1,726 official indoor evaluation pairs and report registration recall (RR) at the benchmark RMSE threshold of 0.2\,m, relative rotation error (RRE), and relative translation error (RTE).
RR is averaged equally over eight scenes. For \method and re-evaluated baselines ($^\ddagger$), RRE/RTE are averaged over successful pairs within each scene and then equally across scenes; REGTR~\citep{yew2022regtr} originally reports scene medians, and \method remains lower under both conventions.
For KITTI, sequences 0--5/6--7/8--10 are used for training/validation/testing. We report rotation error (RE), translation error (TE), and transformation recall (TR), using thresholds of $5^\circ$ and 2\,m for TR.

\textbf{Implementation and inference.}
Our implementation uses PyTorch~\citep{paszke2019pytorch}, spconv~\citep{yan2018second}, and FlashAttention~\citep{dao2022flashattention}.
Experiments use an RTX 3090 GPU and an Intel Xeon Silver 4314 CPU.
Following the sampling budget of BUFFER-X~\citep{seo2025bufferx}, we use farthest point sampling (FPS) to select 1,500 points per view for indoor training and evaluation, with MNN+SVD for pose recovery unless otherwise stated.
Runtime includes network inference and pose recovery, excluding preprocessing; TTA timing also includes repeated passes and rigidity checks. Runtime is measured on the same hardware for all methods with available reproducible implementations. Missing entries reflect unreported results or the lack of an implementation suitable for reproduction.

\begin{table}[tbp]
	\caption{Indoor results on 3DMatch and 3DLoMatch. $^\ddagger$ denotes baseline accuracy re-evaluated with official pretrained models; unmarked accuracy is cited from published results, and \textnormal{n/a} indicates unavailable metrics for the reported setting. $^\dagger$ indicates additional test-time enhancement.}
	\label{tab:Indoor}
	\vspace{1mm}
	\tabcolsep=0.28cm
	\resizebox{\linewidth}{!}{
		\begin{tabular}{c|l|cccc|cccc}
			\toprule
			\midrule
			\multirow[c]{2}{*}[-4pt]{Group}
			& \multicolumn{1}{c|}{\multirow[c]{2}{*}[-4pt]{Method}}
			& \multicolumn{4}{c|}{\textbf{3DMatch}}
			& \multicolumn{4}{c}{\textbf{3DLoMatch}} \\
			\cmidrule(lr){3-6}\cmidrule(lr){7-10}
			\addlinespace[2pt]
			&
			& RRE ($^\circ$) $\downarrow$
			& RTE (m) $\downarrow$
			& RR (\%) $\uparrow$
			& Time (ms) $\downarrow$
			& RRE ($^\circ$) $\downarrow$
			& RTE (m) $\downarrow$
			& RR (\%) $\uparrow$
			& Time (ms) $\downarrow$ \\
			\midrule
			
			\multirow{6}{*}{\rotatebox[origin=c]{90}{\shortstack{RANSAC\\-based~\attsymbol}}}
			& \attsymbol~D3Feat \citep{bai2020d3feat}
			& 2.161 & 0.067 & 81.60 & 412
			& 3.361 & 0.103 & 37.20 & 398 \\
			
			& \attsymbol~FCGF \citep{fcgf}
			& 1.949 & 0.066 & 85.10 & 129
			& 3.147 & 0.100 & 40.10 & 131 \\
			
			& \attsymbol~Predator \citep{huang2021predator}
			& 2.029 & 0.064 & 89.00 & 626
			& 3.048 & 0.093 & 59.80 & 459 \\
			
			& \attsymbol~GeoTrans$^\ddagger$ \citep{qin2022geometric}
			& 1.845 & 0.065 & 92.13 & 174
			& 2.963 & 0.092 & 75.31 & 151 \\
			
			& \attsymbol~BUFFER$^\ddagger$ \citep{ao2023buffer}
			& 1.975 & 0.068 & 92.01 & 245
			& 3.139 & 0.093 & 69.34 & 240 \\
			
			& \attsymbol~BUFFERX \citep{seo2025bufferx}
			& 1.790 & 0.058 & 95.58 & 552
			& 2.839 & 0.096 & 74.18 & 553 \\
			
			\midrule
			
			& \biassymbol~REGTR$^\ddagger$ \citep{yew2022regtr}
			& 1.991 & 0.061 & 91.89 & 45
			& 3.773 & 0.100 & 64.92 & 45 \\
			
			& \biassymbol~PEAL \citep{peal}
			& 1.748 & 0.062 & 94.20 & 1428
			& 2.825 & 0.085 & 78.80 & 1202 \\
			
			& \biassymbol~PARE-Net \citep{yao2024pare}
			& 1.888 & 0.061 & 95.00 & 101
			& 3.084 & 0.090 & 80.50 & 98 \\
			
			& \biassymbol~PSReg \citep{huang2025psreg}
			& \textcolor{black!40}{n/a} & \textcolor{black!40}{n/a} & 95.70 & \textcolor{black!40}{n/a} 
			& \textcolor{black!40}{n/a} & \textcolor{black!40}{n/a} & 79.30 & \textcolor{black!40}{n/a} \\
			
			& \biassymbol~RAP $^\dagger$\citep{pan2025register}
			& \textcolor{black!40}{n/a} & \textcolor{black!40}{n/a} & 95.90 & 372
			& \textcolor{black!40}{n/a} & \textcolor{black!40}{n/a} & 78.78 & 335 \\

			\cmidrule(l){2-10}
			
			& \biassymbol~Ours
			& 1.595 & 0.056 & 95.28 & 59
			& 2.761 & 0.085 & 81.63 & 59 \\
			
			\multirow{-7}{*}{\rotatebox[origin=c]{90}{\shortstack{RANSAC\\-free~\biassymbol}}}
			& \biassymbol~Ours$^\dagger$
			& 1.601 & 0.055 & \textbf{96.41} & 169
			& 2.799 & 0.087 & \textbf{85.32} & 388 \\
			\midrule
			\bottomrule
	\end{tabular}}
	\vspace{-3mm}
\end{table}

\vspace{-4pt}
\subsection{Comparison with State-of-the-Art Methods}
\label{sec:main_results}

\vspace{-4pt}
\textbf{Indoor registration.}
We first evaluate the effectiveness of shared geometry regression for point cloud registration.
As shown in Table~\ref{tab:Indoor}, \method achieves registration recall of 95.28\% on 3DMatch and 81.63\% on 3DLoMatch using the default MNN+SVD inference pipeline.
Compared with REGTR, which directly predicts cross-view correspondence coordinates, \method improves recall by 3.39 and 16.71 percentage points on 3D/LoMatch, respectively, while also achieving lower RRE and RTE.
The larger improvement on 3DLoMatch suggests that predicting a shared geometric configuration provides more robust registration cues when the overlap between observations is limited.
\method also achieves a higher recall than PARE-Net on 3DLoMatch.
Compared with iterative geometry generation method RAP, \method directly predicts the shared configuration in a single forward pass.
It achieves higher recall on 3DLoMatch (81.63\% vs.\ 78.78\%) while reducing inference time from 335\,ms to 59\,ms.
These results demonstrate that shared geometry regression can provide effective correspondence cues, enabling accurate registration with a lightweight deterministic pose recovery stage.

\textbf{Improving robustness with test-time augmentation.}
Explicit canonical predictions enable rigidity-guided test-time selection.
We apply common rotations to both input views and select predictions by their input-to-prediction rigid fitting residuals.
As shown in Table~\ref{tab:Indoor}, this inference-time enhancement improves the registration recall of \method from 95.28\% to 96.41\% on 3DMatch and from 81.63\% to 85.32\% on 3DLoMatch.
The gain is more pronounced on 3DLoMatch, where limited overlap makes canonical prediction more challenging.
Since correspondence extraction and pose recovery remain unchanged, the improvement comes from selecting canonical predictions with better geometric consistency rather than modifying the registration pipeline.
The improved robustness comes at the cost of increased inference time, resulting in 169 and 388\,ms per pair on 3DMatch and 3DLoMatch, respectively.

\textbf{Qualitative analysis of canonical predictions.}
We compare \method with REGTR, another regression-based method that avoids descriptor matching and RANSAC.
REGTR predicts coordinates in the opposite view's frame, whereas \method maps both views into a shared canonical space.
The two predicted point sets exhibit compatible spatial arrangements, allowing their overlapping regions to support mutual nearest-neighbor matching and accurate pose recovery.
These examples illustrate that a shared canonical representation can retain the geometry of both views while making their relative alignment explicit.
The final example shows that visually coherent canonical predictions do not necessarily yield a correct relative pose.

\begin{wraptable}{r}{0.39\textwidth}
	\vspace{-12mm}
	\centering
	\caption{Outdoor results on KITTI.}
	\label{tab:kitti}
	\vspace{2mm}
	\resizebox{\linewidth}{!}{
		\begin{tabular}{l|ccc}
			\toprule
			\midrule
			Method & RE ($^\circ$) & TE (cm) & TR (\%) \\
			\midrule
			Predator~\citep{huang2021predator}      & 0.27 & 6.8  & \textbf{99.8} \\
			SpinNet~\citep{ao2021spinnet}        & 0.47 & 9.9  & 99.1 \\
			CoFiNet~\citep{CoFiNet}        & 0.41 & 8.2  & \textbf{99.8} \\
			GeoTrans~\citep{qin2023geotransformer} & \textbf{0.23} & 6.2 & \textbf{99.8} \\
			BUFFER~\citep{ao2023buffer}          & 0.26 & 7.1  & \textbf{99.8} \\
			PARE-Net~\citep{yao2024pare}   & \textbf{0.23} & \textbf{4.9} & \textbf{99.8} \\
			BUFFERX~\citep{seo2025bufferx} & 0.27 & 7.7 & \textbf{99.8} \\
			Ours                          & 0.24 & 7.7 & \textbf{99.8} \\
			\midrule
			\bottomrule
	\end{tabular}}
	\vspace{-4mm}
\end{wraptable}
\textbf{Outdoor registration.}
Table~\ref{tab:kitti} evaluates \method on KITTI Odometry to assess canonical regression on outdoor LiDAR observations.
\method achieves 99.8\% transformation recall (554/555 pairs), with a rotation error of $0.24^\circ$ and a translation error of 7.7\,cm. 
These results show that the proposed canonical regression framework with MNN+SVD can be applied beyond indoor scenes.

\begin{figure}[t]
	\centering
	\includegraphics[width=\linewidth]{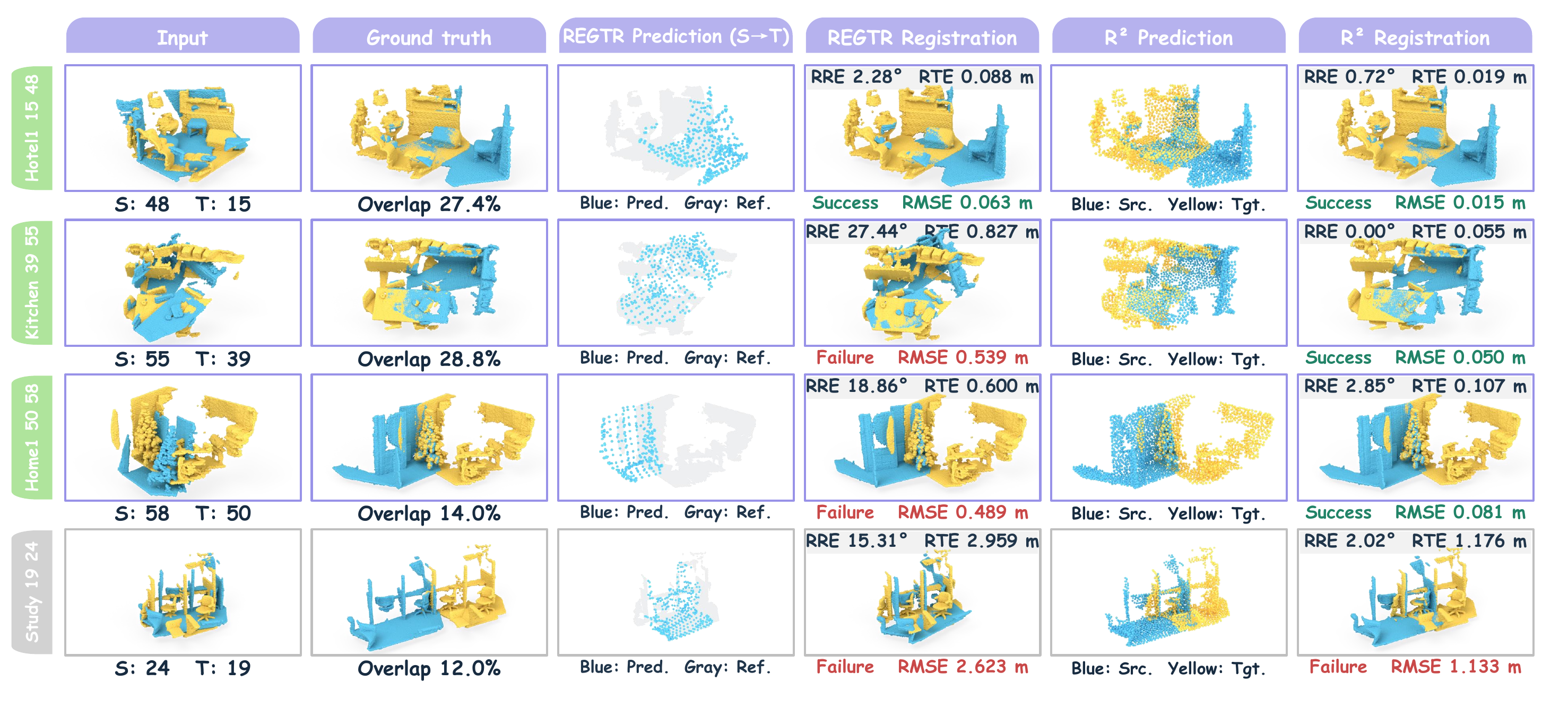}
	\vspace{-8mm}
\caption{\textbf{Prediction spaces and registration outcomes on 3DLoMatch.}
	REGTR shows all source-to-target predictions; gray points show the target scan, not point-wise ground truth.
	Its solver weights bidirectional correspondences by predicted overlap.
	\method shows both canonical outputs.}
	\label{fig:regtr_r2_qualitative}
	\vspace{-3mm}
\end{figure}

\subsection{Ablation Studies}
\label{sec:component_ablations}

We examine how the input representation, training objectives, and pose recovery contribute to registration through shared geometry regression in Table~\ref{tab:ablation}.

\textbf{Network architecture.}
We first examine two architectural choices: absolute positional encoding
and the local feature backbone. Removing absolute positional encoding
reduces RR by 1.61/3.89 pp on 3DMatch/3DLoMatch. This suggests that local
voxel features alone do not fully preserve the point-level spatial
information needed for coordinate regression. Replacing the sparse
convolutional backbone with KPConv yields comparable accuracy, suggesting
that the regression framework is not strongly tied to either backbone.
However, KPConv increases inference time from 59\,ms to 108\,ms per pair.
We therefore adopt sparse convolutions for a better accuracy--efficiency
trade-off.
\suppressfloats[t]
\begin{table}[t]
	\centering
	\caption{\textbf{Component ablations of \method.} Full model: sparse convolutional backbone, absolute positional encoding, $\mathcal{L}_{\mathrm{reg}}+\mathcal{L}_{\mathrm{coup}}$, and MNN+SVD. All entries use FPS1500 without TTA.}
	\label{tab:ablation}
	\tabcolsep=0.28cm
	\resizebox{\linewidth}{!}{
		\begin{tabular}{c|l|cccc|cccc}
			\toprule
			\midrule
			\multirow[c]{2}{*}[-4pt]{Group} & \multicolumn{1}{c|}{\multirow[c]{2}{*}[-4pt]{Setting}}
			& \multicolumn{4}{c|}{\textbf{3DMatch}} & \multicolumn{4}{c}{\textbf{3DLoMatch}} \\
			\cmidrule(lr){3-6}\cmidrule(lr){7-10}
			\addlinespace[2pt]
			& & RRE ($^\circ$) $\downarrow$ & RTE (m) $\downarrow$ & RR (\%) $\uparrow$ & Time (ms) $\downarrow$ & RRE ($^\circ$) $\downarrow$ & RTE (m) $\downarrow$ & RR (\%) $\uparrow$ & Time (ms) $\downarrow$ \\
			\midrule
			\multirow{2}{*}{Network}
			& w/o absolute PE & 1.939 & 0.066 & 93.67 & 59 & 3.499 & 0.099 & 77.74 & 59 \\
			& w/ KPConv & 1.630 & 0.057 & 94.86 & 108 & 2.904 & 0.089 & 81.55 & 107 \\
			\midrule
			\multirow{3}{*}{Supervision}
			& w/o $\mathcal{L}_{\mathrm{coup}}$ & 2.696 & 0.082 & 86.02 & 59 & 4.176 & 0.115 & 52.09 & 59 \\
			& Overlap-weighted $\mathcal{L}_{\mathrm{reg}}$ only & 2.107 & 0.071 & 93.29 & 61 & 3.730 & 0.103 & 73.91 & 61 \\
			& w/o DCS & 1.801 & 0.060 & 94.11 & 59 & 2.982 & 0.091 & 76.50 & 59 \\
			\midrule
			\multirow{3}{*}{\shortstack{Regression\\space}}
			& Opposite-frame & 2.189 & 0.081 & 91.45 & 60 & 4.293 & 0.114 & 65.30 & 59 \\
			& Source-only & 1.912 & 0.060 & 93.09 & 59 & 3.193 & 0.095 & 73.33 & 59 \\
			& Shared target frame & 1.811 & 0.058 & 93.87 & 59 & 3.312 & 0.089 & 75.24 & 60 \\
			\midrule
			\multirow{2}{*}{Pose}
			& Direct rigid fits & 1.642 & 0.061 & 95.34 & 60 & 2.690 & 0.096 & 78.44 & 60 \\
			& MNN + RANSAC & 1.589 & 0.055 & 95.39 & 62 & 2.698 & 0.083 & 82.17 & 64 \\
			\midrule
			\rowcolor{RowColor}
			Reference & \textbf{Full model} & 1.595 & 0.056 & 95.28 & 59 & 2.761 & 0.085 & 81.63 & 59 \\
			\midrule
			\bottomrule
	\end{tabular}}
\vspace{-3mm}
\end{table}

\vspace{-3mm}
\paragraph{Training objectives.}
We next examine how the choice of supervision objectives and their application at intermediate layers affect registration performance.
Using only the coordinate regression loss $\mathcal{L}_{\mathrm{reg}}$ yields limited registration accuracy, particularly on 3DLoMatch.
Weighting the coordinate loss by overlap confidence improves performance, suggesting that emphasizing points with shared observations helps the model learn cross-view alignment.
However, the full objective achieves better registration by retaining equal-weight coordinate supervision over all sampled points and introducing $\mathcal{L}_{\mathrm{coup}}$ to constrain local angular relations across views.
This comparison suggests that, rather than relying solely on overlap weighting to emphasize shared regions, supervising all observed geometry while explicitly constraining the relative arrangement of predictions provides more effective guidance for registration.
We further examine DCS by retaining both objectives only at the final Transformer layer.
Removing intermediate supervision reduces RR to 94.11\%/76.50\% on 3DMatch/3DLoMatch, a drop of 1.17/5.13 percentage points relative to the full model (Table~\ref{tab:ablation}).

\vspace{-3mm}
\paragraph{Regression space.}
To isolate the intrinsic advantage of the prediction space from our supervision designs, we fix all other components and compare four regression formulations (Table~\ref{tab:ablation}). \textit{Opposite-frame} regresses each view into the other’s coordinate system, forcing every anchor to predict in a frame it cannot directly observe; under limited overlap this becomes ill-posed, yielding the lowest recall. Regressing both views into a single common frame (\textit{Shared target}) boosts RR by 2.42/9.94 pp over \textit{Opposite-frame}, and comparing it with \textit{Source-only} confirms that two-sided prediction distributes alignment error more evenly than leaving one view unregressed (+0.78/+1.91 pp). Our \textit{canonical} construction centres the shared frame symmetrically between the two input poses so that neither view bears a disproportionate transform, yielding an additional 1.41/6.39 pp.

\vspace{-3mm}
\begin{wrapfigure}{r}{0.52\textwidth}
	\vspace{-12pt}
	\centering
	\includegraphics[width=\linewidth]{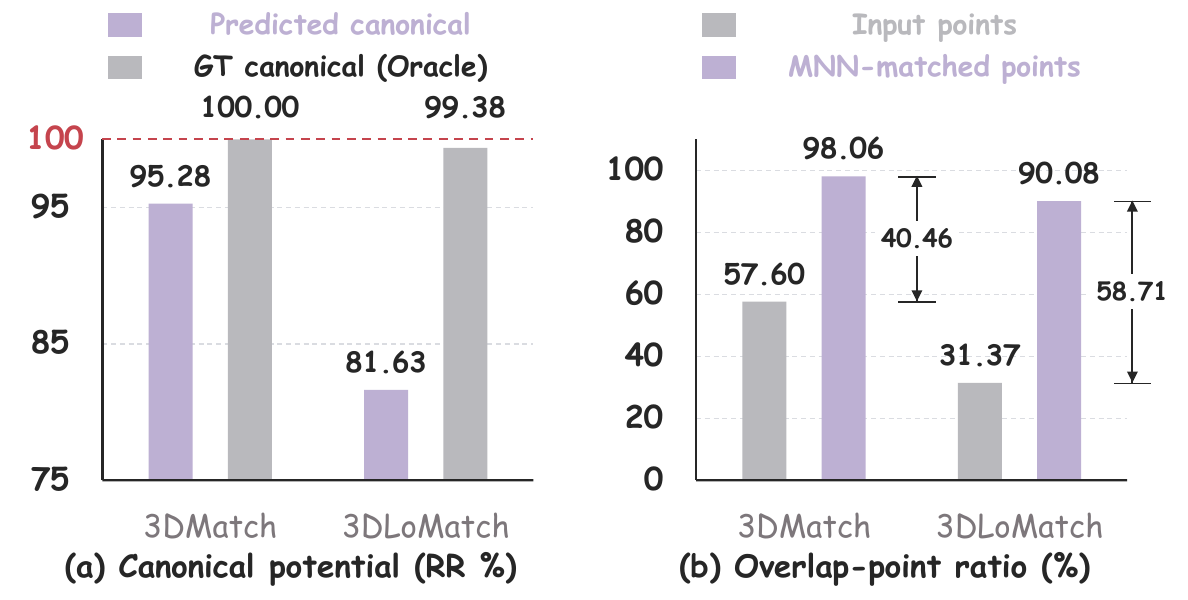}
	\vspace{-1mm}
	\setlength{\abovecaptionskip}{3pt}
	\caption{\textbf{Canonical-space registration and overlap.}
		(a) Recall using predicted versus GT canonical coordinates.
		(b) Overlap-point fractions in inputs and MNN matches, using GT labels for evaluation.}
	\label{fig:canonical_oracle_overlap}
	\vspace{-10.5pt}
\end{wrapfigure}
\paragraph{Pose recovery.}
Finally, we examine how canonical predictions support pose recovery.
Directly fitting each input view to its predicted canonical coordinates
already achieves strong registration performance, indicating that the
predicted geometry itself provides informative pose cues. MNN+SVD further
improves performance on 3DLoMatch, highlighting the benefit of cross-view
matching under limited overlap.
We also replace the Kabsch solver with RANSAC on the same MNN correspondences to test
whether pose recovery relies on robust estimation. RANSAC provides only a
modest improvement (0.11/0.54 pp on 3D/LoMatch). This suggests that
strong registration performance does not rely heavily on RANSAC. We
retain the deterministic closed-form Kabsch solver by default.

\subsection{Analysis of Canonical Regression}
\label{sec:registration_behavior}
\begingroup

\hypersetup{linkcolor=black}
To understand why \hyperlink{paper:title}{geometric regressors are effective point cloud
	registration learners}, we ask:
\emph{\hyperlink{analysis:canonical-potential}{(i) How well can canonical geometry support registration?}
	\hyperlink{analysis:geometry-coupling}{(ii) What makes predicted geometry useful for matching?}
	\hyperlink{analysis:canonical-reliability}{(iii) How accurate and reliable are canonical predictions across the inference pipeline?}
	\hyperlink{analysis:canonicalization-benefits}{(iv) What practical benefits does geometric regression offer?}}
\endgroup

\hypertarget{analysis:canonical-potential}{\textbf{Canonical-space Oracle.}}
We answer the first question by replacing predicted coordinates
with GT canonical coordinates while keeping the sampled inputs
and MNN+SVD pipeline fixed.
The resulting near-perfect registration on both benchmarks
(Figure~\ref{fig:canonical_oracle_overlap}(a)) demonstrates
the potential of shared geometry for registration with a simple
matching and pose recovery pipeline.
Unlike REGTR, which explicitly predicts overlap,
\method relies on MNN matching in the regressed canonical space
to select correspondences.
Figure~\ref{fig:canonical_oracle_overlap}(b) shows that MNN matching
preferentially retains points in overlapping regions,
without an explicit overlap prediction module.

\begin{figure}[t]
	\vspace{-1.5mm}
	\centering
	\includegraphics[width=0.95\linewidth]{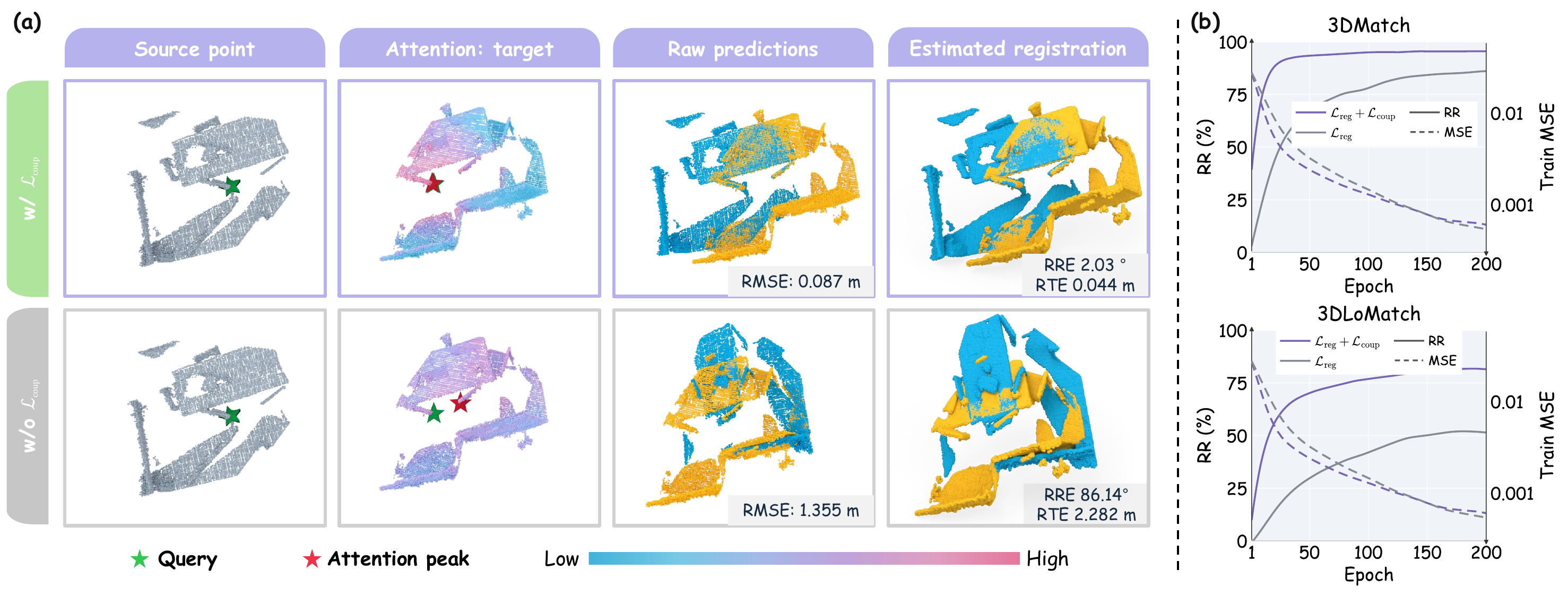}
	\vspace{-3.5mm}
	\caption{\textbf{Geometric coupling shapes geometry for registration.}
		(a) Top/bottom rows use/omit $\mathcal{L}_{\mathrm{coup}}$.
		Green/red markers denote the query/attention peak; attention colors encode response strength.
		Without coupling, attention is diffuse and peaks at a locally similar but incorrect region.
		Coupling concentrates attention around the correct region and improves alignment.
		(b) Coordinate-only supervision yields lower training coordinate MSE but worse registration recall.}
	\label{fig:loss_ablation}
	\vspace{-3mm}
\end{figure}

\hypertarget{analysis:geometry-coupling}{\textbf{Geometric Coupling Analysis.}}
We answer the second question by comparing training with $\mathcal{L}_{\mathrm{reg}}$ alone against training with both losses.
Figure~\ref{fig:loss_ablation}(a) shows that geometric coupling helps avoid incorrect cross-view associations caused by locally similar structures, improving canonical alignment and pose recovery.
The training curves in Figure~\ref{fig:loss_ablation}(b) further show that optimizing $\mathcal{L}_{\mathrm{reg}}$ alone yields lower training coordinate MSE but substantially worse registration recall.
Thus, average point-wise error does not fully capture the quality of geometry required for matching, which depends on the relative arrangement of predictions across views.
Together, these observations suggest that effective geometric regression benefits from supervising both cross-view relations and individual coordinates.

\begin{figure}[t]
	\centering
	\includegraphics[width=0.98\linewidth]{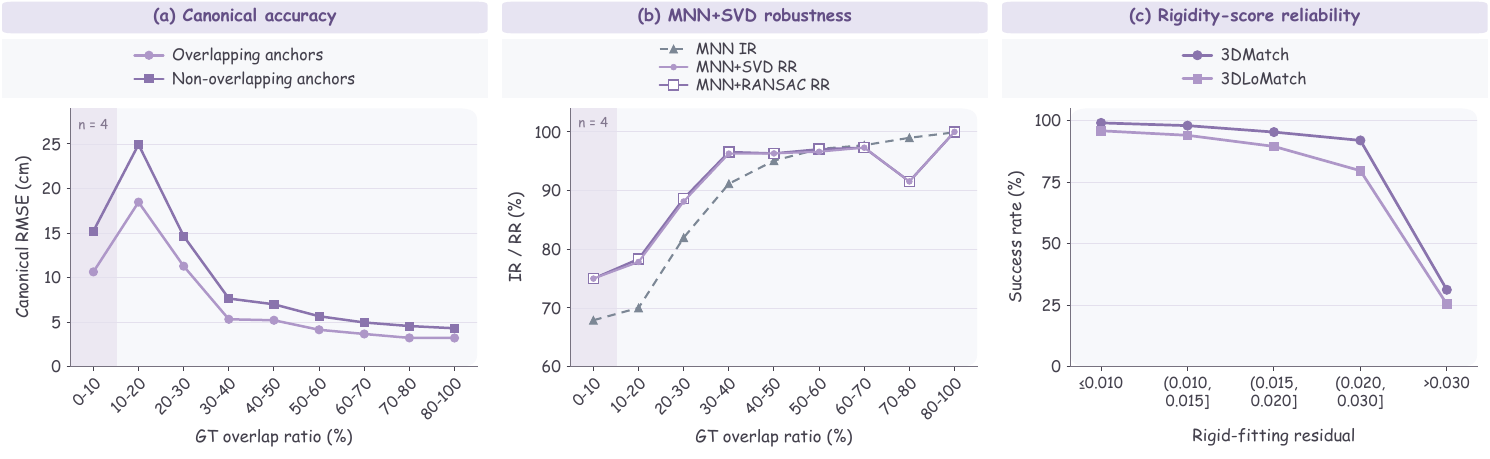}
	\vspace{-2mm}
	\caption{\textbf{Canonical accuracy and registration reliability.}
		(a) GT-referenced canonical RMSE.
		(b) MNN inlier ratios and SVD/RANSAC recall.
		(c) Pre-TTA success rates by normalized rigid-fitting residual.
		Panels (a,b) pool 3DMatch and 3DLoMatch; the shaded 0--10\% bin contains four pairs.}
	\label{fig:canonical_gt_error}
	\vspace{-2mm}
\end{figure}

\hypertarget{analysis:canonical-reliability}{\textbf{Canonical Accuracy and Pipeline Reliability.}}
We answer the third question across coordinate prediction, pose estimation, and quality assessment (Figure~\ref{fig:canonical_gt_error}).
In panels (a,b), we pool all 3DMatch and 3DLoMatch test pairs---including failed registrations---by GT overlap ratio and use a $0.1\,\mathrm{m}$ GT-aligned distance threshold to define overlapping anchors and correspondence inliers (the shaded ${<}10\%$ bin has only four pairs).
\emph{First}, comparing predicted anchors directly against GT canonical targets without extra alignment (per-view RMSE restored to centimeters and averaged across views and pairs), Figure~\ref{fig:canonical_gt_error}(a) shows higher errors in non-overlapping regions, with both regions improving consistently as overlap grows.
\emph{Second}, Figure~\ref{fig:canonical_gt_error}(b) shows that MNN inlier ratios (IR) exceed $91\%$ in all bins with ${\ge}30\%$ overlap, and RANSAC improves within-bin recall over SVD by at most $0.50$ percentage points (primarily at $10\text{--}30\%$ overlap), supporting MNN+SVD as our default solver.
\emph{Third}, grouping pre-TTA predictions by the larger per-view rigid-fitting RMSE in normalized coordinates (Figure~\ref{fig:canonical_gt_error}(c)) shows that lower residuals track higher registration success on both benchmarks, supporting rigidity-guided selection without guaranteeing alignment.

\begin{figure}[t]
	\centering
	\includegraphics[width=0.98\linewidth]{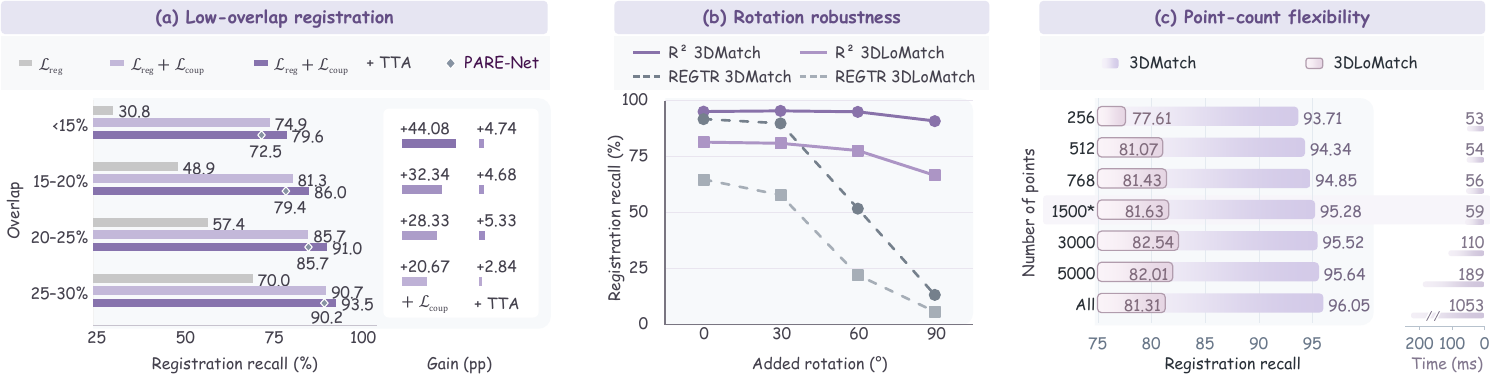}
	\vspace{-2mm}
	\caption{\textbf{Canonicalization benefits.} (a) Low-overlap registration. (b) Recall under added source rotations, without TTA. (c) Inference-time point-count flexibility; $*$ marks the training point count.}
	\label{fig:canonicalization_benefits}
	\vspace{-2mm}
\end{figure}

\hypertarget{analysis:canonicalization-benefits}{\textbf{Canonicalization Benefits.}}
We answer the fourth question through low-overlap registration, robustness to added rotations, and inference flexibility.
As overlap decreases, the full model's advantage over coordinate-only supervision grows (Figure~\ref{fig:canonicalization_benefits}(a)), supporting cross-view geometric constraints under limited shared evidence.
\method also matches or exceeds PARE-Net~\citep{yao2024pare} across all four low-overlap bins.
Its explicit input-to-prediction mapping enables rigidity-guided selection of TTA predictions, further improving low-overlap registration.
Under identical added source rotations from $0^\circ$ to $90^\circ$, with updated ground-truth poses and no TTA, our trained model maintains higher recall with less degradation than the released REGTR checkpoint (Figure~\ref{fig:canonicalization_benefits}(b)).
Interestingly, the model trained with 1,500 anchors per view performs well across inference-time anchor counts (Figure~\ref{fig:canonicalization_benefits}(c)).
Each anchor retrieves local geometric features from the sparse backbone, allowing anchor counts to vary without retraining.
Compact anchor sets already support effective registration; additional anchors bring limited gains at higher computational cost.

\FloatBarrier

\vspace{-2mm}
\section{Conclusion}
\label{sec:conclusion}
\vspace{-2mm}

We presented \method, a point cloud registration framework that casts pairwise registration as one-shot canonical regression into a pair-conditioned canonical space.
With coordinate regression and cross-view geometric coupling losses derived from pairwise poses, \method learns view-consistent structure without annotated point-wise correspondence labels.
At inference time, MNN correspondences in the canonical space are used with a closed-form Kabsch solver, avoiding RANSAC-style sampling in the default pipeline.
Experiments on standard benchmarks show favorable speed--accuracy trade-offs.

\subsection*{AI use statement}
Generative AI tools were used to improve the clarity and readability of the manuscript, assist with literature searches, review and refine the training and evaluation code, and prepare scientific figures. These tools also assisted in checking experimental protocols and interpreting evaluation results. The authors reviewed all AI-assisted work and take full responsibility for the manuscript, code, and reported results.

\subsection*{Ethics statement}

This work studies point cloud registration using existing public indoor and outdoor benchmarks. It does not involve new data collection or experiments with human participants. Applications involving captured environments should respect privacy and the permitted uses of the underlying data.

\subsection*{Reproducibility statement}

Section~\ref{sec:merge} describes the network architecture, training objectives, and inference procedure, while Section~\ref{sec:experimental_setup} specifies the benchmarks and evaluation settings. Source code and pretrained models are publicly available at \url{https://github.com/DengH293/R2}.

\section*{Acknowledgments}
This work was supported by the New Generation Artificial Intelligence-National Science and Technology Major Project under Grant No. 2025ZD0124204, the National Natural Science Foundation of China under Grant Nos. U24A20252 and 62327808, the Fundamental Research Funds for the Central Universities under Grant No. xtr062025010, the Fundamental and Interdisciplinary Disciplines Breakthrough Plan of the Ministry of Education of China under Grant No. JYB2025XDXM504, and the Guangdong Major Project of Basic and Applied Basic Research under Grant No. 2023B0303000009.

\par
\endgroup

\end{document}